\documentclass[11pt]{article}
\usepackage[preprint]{acl}
\usepackage{times}
\usepackage{latexsym}
\usepackage[T1]{fontenc}
\usepackage[utf8]{inputenc}
\usepackage{microtype}
\IfFileExists{inconsolata.sty}{\usepackage{inconsolata}}{}
\usepackage{graphicx}
\usepackage{amsmath}
\usepackage{booktabs}
\usepackage{multirow}
\usepackage{colortbl}
\definecolor{bestblue}{rgb}{0.88,0.93,0.99}
\newcommand{\best}[1]{\cellcolor{bestblue}\textbf{#1}}

\title{Train Short, Draft Long:\\
Extending the Prediction Horizon of Block Diffusion Drafters}
\author{
  Jiahao Kuang\textsuperscript{1}\qquad
  Yuanbin Wu\textsuperscript{1,\textasteriskcentered}\qquad
  Tao Ji\textsuperscript{2,\textasteriskcentered} \\
  \textsuperscript{1}East China Normal University \qquad
  \textsuperscript{2}Fudan University \\
  {\normalfont\small
    \href{mailto:jhkuang@stu.ecnu.edu.cn}{\texttt{jhkuang@stu.ecnu.edu.cn}} \quad
    \href{mailto:ybwu@cs.ecnu.edu.cn}{\texttt{ybwu@cs.ecnu.edu.cn}} \quad
    \href{mailto:taoji@fudan.edu.cn}{\texttt{taoji@fudan.edu.cn}}} \\
  {\normalfont\small \textsuperscript{\textasteriskcentered}Corresponding authors.}
}
\date{December 2026}

\begin{document}
\maketitle

\begin{abstract}
Speculative decoding accelerates language model inference by letting a target model verify several tokens from a smaller drafter in parallel.
Parallel block diffusion drafters reduce sequential work by proposing an entire block in one backbone pass.
However, we find that they can correctly predict tokens beyond their training block size.
We introduce \textbf{DStretch}, a training-free method for block-size extrapolation.
We propose a carefully designed attention mask that hides the extension from native queries and all later positions from each added query.
On SPEED-Bench, extending DSpark and DFlash drafts from seven to fourteen tokens with DStretch increases mean acceptance length by 9.59--15.95\% over naive bidirectional extension.
Moreover, the accepted native prefix length remains unchanged at almost all starts.
With two positions added by DStretch, our five-token DSpark drafter for Qwen3-4B reaches 99.23\% of our seven-token drafter's mean acceptance length while using an estimated 20\% fewer matrix FLOPs per training step.
\mbox{Code: \href{https://github.com/Knlife/DStretch}{https://github.com/Knlife/DStretch}.}
\end{abstract}

\section{Introduction}
\label{sec:introduction}

Speculative decoding accelerates autoregressive generation by having a lightweight drafter propose several tokens for a larger target model to verify in parallel \citep{leviathan2023fast,chen2023accelerating}.
Autoregressive drafters such as EAGLE build a continuation one step at a time \citep{li2024eagle,li2025eagle3}.
Parallel block drafters reduce this sequential work by computing representations for an entire block in one backbone pass \citep{stern2018blockwise,chen2026dflash}.

\begin{figure}[!t]
  \centering
  \includegraphics[width=\columnwidth]{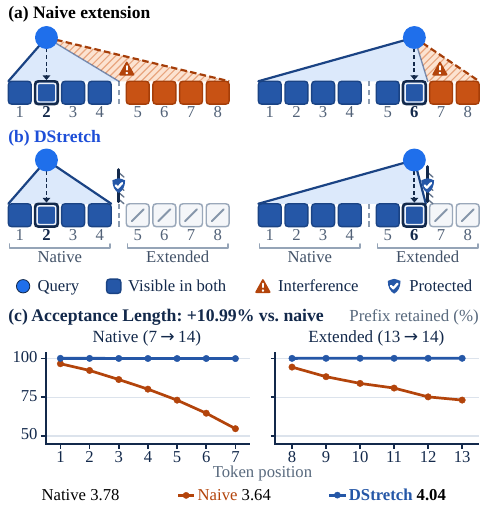}
  \caption{Overview of block-size extrapolation. Queries at positions 2 (native) and 6 (extended) illustrate how (a) naive extension can disrupt native and earlier extended predictions and (b) DStretch blocks both paths. (c) Native and extension prefix retention for DSpark with Qwen3-4B on SPEED-Bench. Mean acceptance lengths come from separate full-response replays.}
  \label{fig:overview}
\end{figure}

One way to draft in parallel is to predict masked tokens, as in masked diffusion language models \citep{sahoo2024masked,nie2025llada}.
DFlash, for example, conditions these predictions on features from the target model \citep{chen2026dflash}.
DSpark retains the parallel backbone and adds a lightweight Markov head to link successive predictions \citep{cheng2026dspark}.
Both drafters train on blocks of a fixed size.
At inference, they typically reuse that size, fixing the number of tokens proposed per pass.

Does a fixed draft length limit how many tokens a drafter can correctly predict in one pass?
The DSpark and DFlash checkpoints for Qwen3-4B each propose seven tokens per round.
On SPEED-Bench \citep{abramovich2026speedbench}, the target accepts all seven in 16.7\% of DSpark rounds and 11.3\% of DFlash rounds.
We revisit fully accepted DSpark rounds with at least 15 reference tokens remaining, append one mask, and recompute the entire draft from the same prefix.
In 71.7\% of these rounds, all eight predictions match the target.

These matches suggest that the training block can cut a correct continuation short.
Context length extrapolation asks a model to process longer inputs than it saw during training \citep{press2022train,chen2023position,peng2024yarn}.
In \emph{block-size extrapolation}, we hold the input prefix fixed and increase the draft length beyond the block size used in training.
However, with naive bidirectional attention, appending mask tokens can degrade predictions both in the native block and earlier in the extension (Figure~\ref{fig:overview}(a)).
A single new error can shorten the accepted prefix.
\emph{Can we extend the draft while preserving predictions in the native block?}

We propose \textbf{DStretch}, which changes the attention mask at inference time (Figure~\ref{fig:overview}(b)).
In every layer, native positions retain bidirectional attention within the original block and cannot see the extension.
Each added position can attend to the entire native block, all earlier added positions, and itself.
No added position can influence a native position or an earlier added position, yet the backbone processes the entire draft in parallel.
For DSpark with Qwen3-4B, DStretch retains matching prefixes in both regions more often than naive extension (Figure~\ref{fig:overview}(c)).
An optional variant, \emph{Delayed Stretch}, introduces the extra positions partway through the backbone to reduce computation in the early layers.
On SPEED-Bench with Qwen3-4B and Qwen3-8B, DStretch extends each draft from seven to fourteen tokens.
At this width, DStretch raises mean acceptance length across domains by 9.59--15.95\% over naive bidirectional extension.
Across the four drafter--target pairs, the gains over native seven-token drafts are roughly 3--7\%.

For Qwen3-4B, we train DSpark on five- and seven-token blocks.
With DStretch adding two positions, the five-token drafter reaches 99.23\% of the seven-token drafter's mean acceptance length while using about 20\% less estimated matrix compute per training step (Appendix~\ref{app:width-cost}).

We make three contributions.
(1)~We show that parallel drafters can extrapolate beyond their training block size.
(2)~We introduce DStretch, a training-free method for block-size extrapolation of block-parallel drafters with a causal extension mask.
We prove that the mask preserves the predictions in both the native block and the existing extension prefix as the draft grows.
(3)~Without retraining, DStretch raises mean acceptance length on SPEED-Bench by 9.59--15.95\% over naive extension and 3.17--7.38\% over native drafting.

\section{Drafting Beyond the Native Block}
\label{sec:motivation}

\subsection{Drafters Can Predict One More Token}
\label{sec:beyond-native}

Parallel drafters typically use the same block size at training and inference \citep{chen2026dflash,cheng2026dspark}.
This caps the number of tokens the target can accept from each draft.
We are curious whether the fixed block size limits how far the drafter can predict.

\begin{figure}[!htb]
  \centering
  \includegraphics[width=\linewidth]{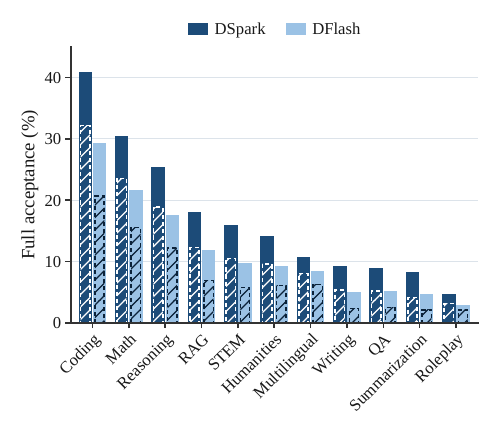}
  \caption{Full acceptance with Qwen3-4B. Solid bars show rounds in which all seven native tokens match. Hatched regions with dashed outlines mark the subset that also matches all eight after we append one mask and recompute the draft. Both use all eligible rounds in each domain as the denominator (Table~\ref{tab:domain-acceptance}).}
  \label{fig:native-acceptance}
\end{figure}

We evaluate DSpark and DFlash with Qwen3-4B on the \emph{Qualitative} split of SPEED-Bench \citep{abramovich2026speedbench}.
We consider native rounds with at least 15 reference tokens remaining.
Both drafters produce fully accepted seven-token blocks in all eleven domains (Figure~\ref{fig:native-acceptance}).
Full acceptance is most frequent in coding, at 40.9\% for DSpark and 29.3\% for DFlash.
For rounds in which all seven proposals were accepted, we append one mask token and recompute all eight predictions with full bidirectional attention.
In coding, all eight match in 78.6\% of these rounds for DSpark and 70.7\% for DFlash.
Across all domains, the corresponding rates are 71.7\% and 66.5\% (Appendix~\ref{app:prefixes}).

\subsection{Naive Extension Can Hurt Acceptance}
\label{sec:naive-extension}

Let $H$ denote the native draft length and $E$ the number of extra positions.
Naive extension appends $E$ mask tokens and retains full bidirectional attention across all native and added slots.
The native positions can now attend to the extension, so even the original predictions can change.

\begin{samepage}
Let $A_E(r)$ be the length of the matching draft prefix in round $r$.
The prefix acceptance rate at position $j$ is the fraction of rounds in $\mathcal R$ that match through that position,
\begin{equation}
  \label{eq:prefix-acceptance}
  p_E(j;\mathcal R) =
  \frac{|\{r \in \mathcal R \mid A_E(r) \geq j\}|}{|\mathcal R|}.
\end{equation}
\end{samepage}
Summing over positions gives the mean number of accepted draft tokens per round.
Acceptance length also counts the target's correction or bonus token and weights domains equally,
\begin{equation}
  \label{eq:acceptance-length}
  \tau_E = 1 + \frac{1}{|\mathcal D|}\sum_{d \in \mathcal D}
  \sum_{j=1}^{H+E} p_E(j;\mathcal R_{E,d}),
\end{equation}
where $\mathcal R_{E,d}$ contains the rounds reached at draft length $H+E$ in domain $d \in \mathcal D$.

For DSpark and DFlash, we set $H=7$ and vary $E \in \{0,\ldots,7\}$.
Verification accepts only a matching prefix.
The target can therefore accept a token in the extension only if all $H$ native predictions are correct.

\begin{figure}[!t]
  \centering
  \includegraphics[width=\linewidth]{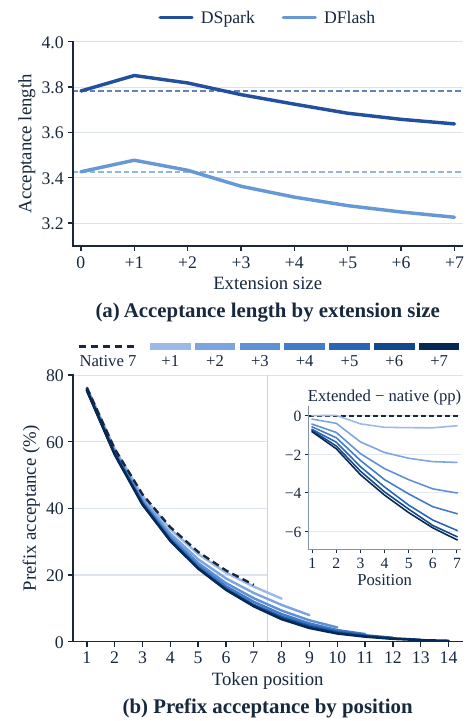}
  \caption{Full attention with Qwen3-4B. (a) Each width follows its own trajectory with equal domain weights. Dashes mark native baselines. (b) DSpark at shared eligible starts pooled across domains. The inset shows changes in percentage points.}
  \label{fig:prefix-tradeoff}
\end{figure}

On full responses, one extra mask increases acceptance length by 1.8\% for DSpark and 1.5\% for DFlash (Figure~\ref{fig:prefix-tradeoff}(a)).
Acceptance length then declines with each additional mask and falls below the native baseline for both drafters from $E=3$ onward.
At fixed starting points, the fraction of DSpark drafts that match all seven native positions falls steadily from 17.0\% at $E=0$ to 10.6\% at $E=7$ (Figure~\ref{fig:prefix-tradeoff}(b)).
At $E=7$, matches in the extension offset only 60\% of the net loss in accepted native tokens across these starts.

Taken together, these results show that parallel diffusion drafters can predict beyond their native block size.
The challenge is to extend the draft without losing the matches that let verification reach the extension.

\section{DStretch}
\label{sec:dstretch}

\begin{figure*}[t]
  \centering
  \includegraphics[width=\textwidth]{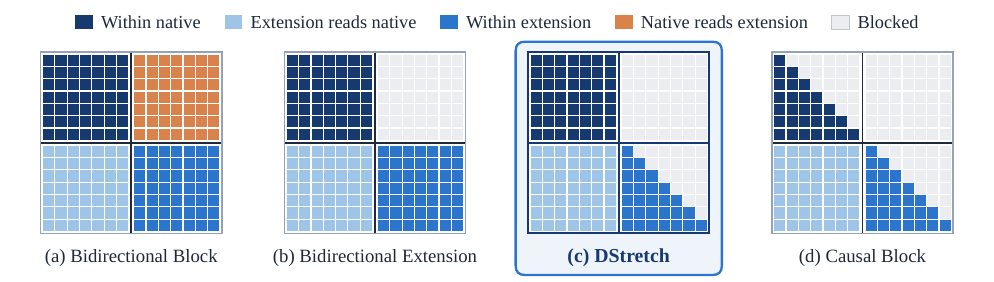}
  \caption{Attention within a draft of seven native and seven extended slots. Rows are queries and columns are keys. Removing the orange connections in (a) protects the native block in (b). DStretch (c) also hides later positions within the extension. The fully causal mask (d) removes native connections as well.}
  \label{fig:attention-masks}
\end{figure*}

To protect native predictions during block-size extrapolation, we design an attention mask that hides newly appended positions from existing queries (Section~\ref{sec:causal-extension}).
We then prove that, at a fixed round start, this mask preserves predictions in both the native block and the existing extension prefix as the draft grows (Section~\ref{sec:preservation}).

\subsection{Causal Extension of a Bidirectional Block}
\label{sec:causal-extension}

At the start of each round, the drafter receives the target history and the last committed token, which anchors the draft.
Let $H$ be the number of native candidates and $Q$ the number of backbone input slots used to produce them.
DStretch keeps the native slots in place and appends $E$ consecutive mask slots.
In one forward pass, the backbone processes $Q+E$ slots and the drafter proposes $H+E$ tokens.

\paragraph{Protecting the native block.}
Under full attention, appending a mask introduces a new key and value for every native query.
Even if the new value contributes little, the key can change the softmax weights on the original values.
We exclude all new keys from the native queries in every layer.
The native slots still attend to one another in both directions, and the new slots can read the entire native block (Figure~\ref{fig:attention-masks}(b)).

\paragraph{Extending the block causally.}
The first added prediction now faces the same problem as the native predictions.
If it depends on later masks, asking for a longer extension can change the very first token needed to enter it.
We therefore let each added query attend only to itself and earlier slots (Figure~\ref{fig:attention-masks}(c)).
With queries as rows, keys as columns and ones denoting visible keys, the draft portion of the mask is
\begin{equation}
  \label{eq:dstretch-mask}
  M_E =
  \begin{bmatrix}
    \mathbf{1}_{Q\times Q} & \mathbf{0}_{Q\times E} \\
    \mathbf{1}_{E\times Q} & L_E
  \end{bmatrix},
\end{equation}
where $L_E$ is lower triangular with ones on and below the diagonal.
All slots retain access to the same target history.

Consider the four native and four extended slots in Figure~\ref{fig:overview}.
The second query can read the third and fourth slots, just as it could before extension.
The sixth query reads slots one through six, including the first added slot.
It reads that slot's representation from the preceding layer without waiting for a token prediction.
With the weights, prediction heads and readout unchanged, all eight slots thus pass through the backbone in parallel during a single forward pass.

\subsection{DStretch Preserves Existing Predictions}
\label{sec:preservation}

Compare a native draft and its extension at the same round start.
Keep the target history, weights, native inputs and native position encodings fixed.
Assume exact arithmetic, positionwise backbone operations outside attention and a deterministic greedy readout that depends only on the current and earlier states, the anchor and earlier predictions.
Under these conditions, DStretch preserves all $H$ native predictions.

The first $Q$ states agree at the input.
If they agree at the start of a layer, the zero block in Equation~\eqref{eq:dstretch-mask} gives every native query the same visible keys, values and softmax denominator in both drafts.
The attention outputs, residual updates and positionwise transformations therefore agree.
Induction over layers gives identical final native states.
For DFlash this suffices to recover the same tokens.
For DSpark the first readout uses the same anchor, so induction over the previous token gives the same result.

\paragraph{Which rounds can gain?}
A mismatch within the native block stays at the same position.
If the native block matches in full, every additional consecutive match lengthens the accepted prefix by one.
Thus $\min(A_E(r),H)=A_0(r)$ and, on a common set of starts $\mathcal R$, $p_E(j;\mathcal R)=p_0(j;\mathcal R)$ for $j\leq H$.
Suppressing $r$ and writing $(x)_+=\max(x,0)$, we obtain
\begin{equation}
  \label{eq:accepted-decomp}
  \begin{aligned}
    A_E-A_0 &= \min(A_E,H)-A_0 \\
             &\quad + (A_E-H)_+ \\
             &= (A_E-H)_+ \geq 0.
  \end{aligned}
\end{equation}
The first term measures the change inside the native block.
It vanishes even if the added slots attend bidirectionally to one another.
The causal triangle gives a stronger property.
If we append yet another mask, none of the existing queries can see it, so the same argument preserves the previous extension as well (Appendix~\ref{app:proofs}).

The guarantee compares drafts at a shared start.
An extra match can shift the next round start, so preserving a prefix at a shared start does not guarantee a gain over a complete response.
We therefore evaluate complete responses in Section~\ref{sec:main-results} and measure deviations from exact preservation in BF16 in Appendix~\ref{app:proofs}.

\begin{figure*}[!t]
  \centering
  \includegraphics[width=\textwidth]{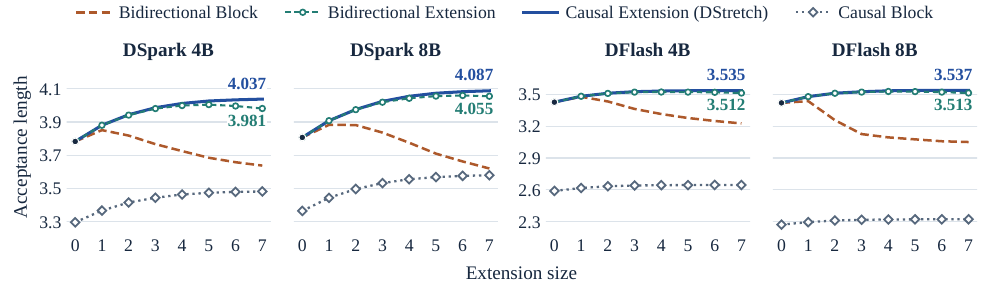}
  \caption{Acceptance length for all four masks on the full split. Each curve shows eight measured widths. At size zero the Causal Block already changes native attention. Vertical scales differ by architecture.}
  \label{fig:mask-widths}
\end{figure*}

\paragraph{Delayed Stretch.}
The same mask lets the native block run alone for the first $d$ layers.
At that point we copy the last native slot's residual state into each new slot and assign the copies distinct rotary positions.
The remaining layers process both regions together.
This variant tests how much computation the added positions can share with the native block (Section~\ref{sec:delayed}).
By default, all slots participate from the first layer (Full Stretch).

\section{Experiments}
\label{sec:experiments}

\subsection*{Experimental Setup}

\paragraph{Target models and drafters.}
We pair Qwen3-4B and Qwen3-8B \citep{yang2025qwen3} with the five-layer DSpark and DFlash checkpoints released with DSpark \citep{cheng2026dspark,chen2026dflash}.
Each checkpoint natively proposes seven tokens, and we add up to seven positions without updating any weights.
The native baseline uses the original block and attention mask.
We also compare with naive bidirectional extension at the same draft length to isolate the effect of the mask.

\paragraph{Training.}
For Qwen3-4B, we train an additional set of drafters with the DeepSpec training pipeline \citep{cheng2026dspark}.
For each architecture, we train one model at each of three widths, four, five and seven proposals (b4, b5 and b7).
All six runs use PerfectBlend responses regenerated by Qwen3-4B, a global batch of 512 and 26,160 updates.
We evaluate the final checkpoints in Section~\ref{sec:train-short}.

\paragraph{Data and evaluation.}
We use the Qualitative split of SPEED-Bench \citep{abramovich2026speedbench}, with 880 conversations across eleven domains.
For each target, we generate greedy responses in BF16 with thinking disabled and a limit of 512 tokens per turn.
We replay each response with full verification.
Each method advances along the same reference by its own accepted prefix plus one target token, stopping at the end of the response.

\paragraph{Metrics.}
We report acceptance length (Equation~\eqref{eq:acceptance-length}), averaging over decoding rounds within each domain and weighting domains equally.
To study where methods differ, we also compare predictions at the same starting positions.

See Appendix~\ref{app:training} for training, \ref{app:evaluation} for replay and \ref{app:prefixes} for matched starts.

\subsection{Main Results}
\label{sec:main-results}

\begin{table}[t]
  \centering
  \small
  \begin{tabular*}{\linewidth}{@{\extracolsep{\fill}}l@{}l@{}c@{}c@{}c@{}}
    \toprule
    Target & Drafter & Native & Naive & DStretch \\
    \midrule
    \multirow{2}{*}{Qwen3-4B} & DSpark & 3.783 & 3.637 & \textbf{4.037} \\
     & DFlash & 3.427 & 3.226 & \textbf{3.535} \\
    \midrule
    \multirow{2}{*}{Qwen3-8B} & DSpark & 3.807 & 3.620 & \textbf{4.087} \\
     & DFlash & 3.420 & 3.051 & \textbf{3.537} \\
    \bottomrule
  \end{tabular*}
  \caption{Mean acceptance length with 7 proposals for Native and 14 for Naive (fully bidirectional) and DStretch.}
  \label{tab:main-results}
\end{table}

DStretch raises mean acceptance length over native drafting for all four drafter--target pairs (Table~\ref{tab:main-results}).
DSpark gains 6.73\% to 7.38\% over native drafting and DFlash gains 3.17\% to 3.44\%.
The paired 95\% intervals for these gains over native drafting have lower bounds of 2.95\% to 6.96\%.
At the same fourteen-token budget, DStretch improves on naive extension by 9.59\% to 15.95\%.
The latter comparison holds both the weights and the number of proposals fixed.

Relative to native drafting, DStretch improves acceptance length in all eleven domains for every pair.
Coding gives the largest relative gain in every case, reaching 15.27\% for DSpark and 7.27\% for DFlash with Qwen3-8B.
This is also the domain where both Qwen3-4B drafters most often exhaust their native block (Figure~\ref{fig:native-acceptance}).
Each such round gives the extension a chance to contribute.

\subsection{Ablations and Discussion}
\label{sec:ablations}

\subsubsection{Attention Masks and Block Boundaries}
\label{sec:mask-ablation}

Figure~\ref{fig:mask-widths} varies the draft length under the four masks in Figure~\ref{fig:attention-masks}.
We change one part of the mask at a time.
Table~\ref{tab:mask-ablation} gives acceptance lengths for $E=0,\ldots,7$.

\paragraph{Protecting the native block.}
Hiding the new keys from native queries while retaining bidirectional attention within both regions gives the largest improvement.
At fourteen proposals, this change alone raises acceptance length by 8.88\% to 15.16\% over full attention.
On the full split, we revisit rounds on the native trajectory where DFlash with Qwen3-8B matches all seven tokens and at least fifteen reference tokens remain.
Naive extension retains all seven matches at only 30.36\% of these starts.
Blocking access to the new keys in every layer raises retention to 99.77\%.

\paragraph{Where does causality help?}
Both Bidirectional Extension (Figure~\ref{fig:attention-masks}(b)) and DStretch (Figure~\ref{fig:attention-masks}(c)) protect the native block and differ only in whether attention within the extension is causal.
They coincide with one added slot, and with two they differ by less than 0.07\%.
For three to seven added slots, DStretch gives higher acceptance length for every pair, reaching a 0.65\% to 1.42\% advantage at seven.
Causal attention preserves earlier added predictions as the extension grows (Section~\ref{sec:preservation}).
Applying it to the native block as well removes learned bidirectional links and lowers acceptance length by 12.43\% to 34.34\% at fourteen proposals relative to DStretch.

\begin{figure}[t]
  \centering
  \includegraphics[width=\linewidth]{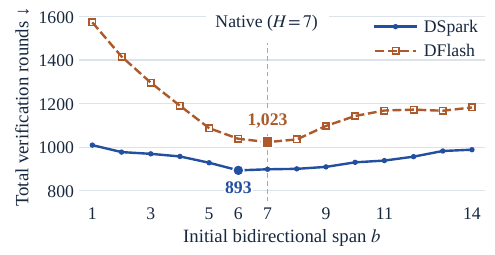}
  \caption{Total verification rounds on 36 fixed Qwen3-8B responses, separate from the main evaluation. We use four responses per domain across nine domains, each with 128 tokens. Positions after $b$ attend causally. Fewer rounds are better.}
  \label{fig:attention-boundary}
\end{figure}

\paragraph{Where should the bidirectional block end?}
With 14 proposals, we vary the length $b$ of the initial bidirectional span from 1 to 14.
For Qwen3-8B, we use the same seven-token DSpark and DFlash checkpoints from DeepSpec as in the main comparison.
Only $b=H=7$ preserves all native bidirectional links while hiding added keys from native queries.
DFlash needs the fewest verification rounds at $b=7$, while DSpark needs five more rounds there than at its minimum at $b=6$ (Figure~\ref{fig:attention-boundary}).

\subsubsection{When Do Acceptance Gains Level Off?}
\label{sec:level-off}

\begin{figure}[!t]
  \centering
  \includegraphics[width=\linewidth]{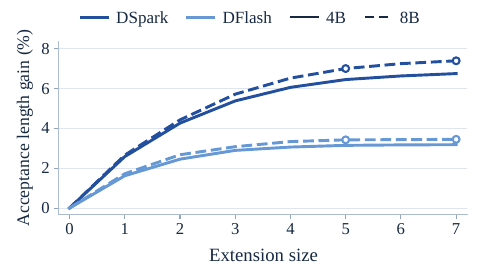}
  \caption{Percent gain in acceptance length over each published drafter's native block on the full split. The horizontal axis is extension size $E$, and each curve starts at its native baseline. Curves show all four drafter--target pairs.}
  \label{fig:inference-widths}
\end{figure}

The curves in Figure~\ref{fig:inference-widths} show percentage gains over each drafter's native baseline and complement the absolute acceptance lengths in Figure~\ref{fig:mask-widths}.
All four published drafters improve on their native baselines at every extension size we test.
The gains accumulate at different rates.
With one added position, DFlash already obtains about half of its gain at seven, compared with just over a third for DSpark.
With three added positions, these shares reach 89--91\% and 77--80\%.

The prefix rule helps explain why the curves flatten.
A correct eighth prediction counts whenever the native block matches.
A correct fourteenth prediction counts only if all thirteen preceding predictions match.
By five added positions, the four pairs have realized about 95--99\% of their gain at seven.
For DFlash with Qwen3-8B, the gains over native drafting are nearly identical at six and seven added positions (3.43\% and 3.44\%).

\subsubsection{Train Short, Draft Long}
\label{sec:train-short}

\begin{figure}[!t]
  \centering
  \includegraphics[width=\linewidth]{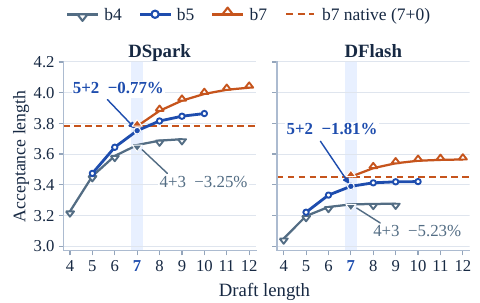}
  \caption{Absolute acceptance length of the self-trained Qwen3-4B drafters on 880 conversations. The horizontal axis is draft length in proposals. Each curve starts at its training width and adds positions with DStretch. A dashed line marks native b7, and labels at draft length seven compare 4+3 and 5+2 with 7+0.}
  \label{fig:draft-widths}
\end{figure}

\begin{figure*}[!t]
  \centering
  \includegraphics[width=\textwidth]{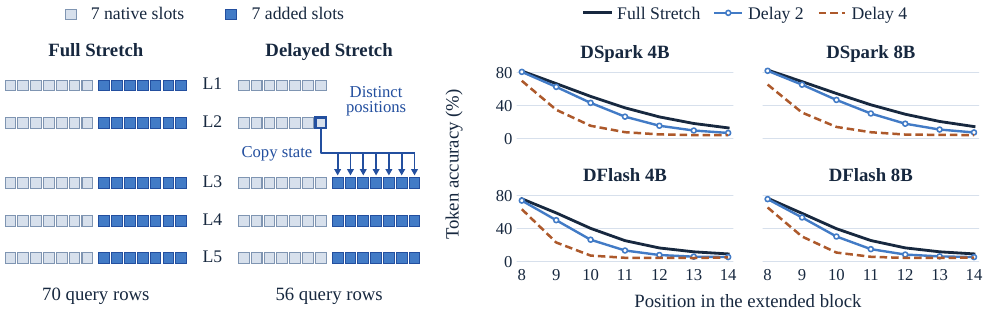}
  \caption{A two-layer delay in five-layer DSpark and DFlash (left) and token accuracy for three of the five delays on the full split (right). Each square represents one query row. We score positions 8--14 independently, even after a mismatch.}
  \label{fig:delayed-stretch}
\end{figure*}

We reverse the comparison by holding the number of proposals fixed and varying the block length used in training.
Figure~\ref{fig:draft-widths} plots our own b4, b5 and b7 checkpoints against total draft length on the full split.
At seven proposals, we compare b4 extended by three positions and b5 extended by two with the native b7 model of the same architecture.

For DSpark, extending b5 raises acceptance length from 3.474 to 3.752, compared with 3.781 for b7.
This recovers 91\% of the gap between the two native widths, leaving extended b5 just 0.77\% below b7.
DFlash recovers 73\% of its gap and remains 1.81\% below b7.
Extending b4 leaves larger shortfalls below b7, at 3.25\% for DSpark and 5.23\% for DFlash.

We also compare DStretch with the Bidirectional Block (Figure~\ref{fig:attention-masks}(a)) using the same b4 checkpoints and seven proposals. DStretch raises acceptance length by 5.85\% for DSpark and 19.07\% for DFlash.
This isolates the effect of the mask from that of adding three extra positions.

The choice of baseline matters once draft length exceeds seven.
At eight proposals, DSpark b5 exceeds the seven-token native b7 baseline by 0.90\%.
When we also extend b7 to eight proposals, b5 trails it by 1.71\%.
Across all fourteen comparisons at matched draft lengths, b7 stays ahead.

Shorter blocks also change how much supervision a training step provides.
In a separate single-H200 benchmark with step-3,000 checkpoints and a fixed batch, a b5 update takes 21.37\% less time than b7 for DSpark and 19.52\% less for DFlash, but covers 28.41\% fewer labels.
The time per supervised label therefore rises (Appendix~\ref{app:width-cost}).

\subsubsection{Understanding Delayed Stretch}
\label{sec:delayed}

\begin{table}[!htb]
  \centering
  \small
  \begin{tabular*}{\linewidth}{@{\extracolsep{\fill}}c@{}c@{}c@{}c@{}c@{}c@{}}
    \toprule
    \multirow{2}{*}{Delay} & \multirow{2}{*}{Saved} & \multicolumn{2}{c@{}}{DSpark} & \multicolumn{2}{c@{}}{DFlash} \\
    \cmidrule(l){3-4}\cmidrule(l){5-6}
    & & 4B & 8B & 4B & 8B \\
    \midrule
    0 & 0\% & \textbf{100\%} & \textbf{100\%} & \textbf{100\%} & \textbf{100\%} \\
    1 & 10\% & 93.87\% & 92.61\% & 91.21\% & 94.70\% \\
    2 & 20\% & 87.80\% & 85.75\% & 83.70\% & 86.86\% \\
    3 & 30\% & 81.03\% & 75.96\% & 72.49\% & 57.91\% \\
    4 & 40\% & 57.25\% & 47.57\% & 53.54\% & 57.78\% \\
    \bottomrule
  \end{tabular*}
  \caption{Saved reports the percentage of backbone query rows skipped relative to Full Stretch ($d=0$). Each model column reports the share of Full Stretch's gain in mean acceptance length over native drafting retained at delay $d$.}
  \label{tab:delay-ablation}
\end{table}

Can we extend drafts without appending mask tokens at the input?
Delayed Stretch, our alternative to Full Stretch, runs only the seven native slots through the first $d$ of five decoder layers.
It then copies the last slot's residual state into seven added slots with distinct positions, jointly processing all 14 in the remaining layers.

Mean acceptance length decreases with each additional layer of delay ($d=0,\ldots,4$) for all four drafter--target pairs (Table~\ref{tab:delay-ablation}).
For example, a two-layer delay ($d=2$) uses 20\% fewer backbone query rows than Full Stretch yet retains 83.70--87.80\% of its acceptance-length gain over native drafting.
At starts where native drafting and all five settings correctly predict the first seven tokens, token-accuracy losses for $d=2$ relative to Full Stretch peak at positions 10--12 (Figure~\ref{fig:delayed-stretch}).

Added positions can thus reuse the native block's early computation (Appendix~\ref{app:interventions}) at a cost in acceptance length.
Full Stretch remains our default because it achieves the highest acceptance length.

\section{Related Work}
\label{sec:related}

\paragraph{Speculative decoding.}
A target verifies proposals in parallel and applies an acceptance and correction rule that preserves its distribution \citep{leviathan2023fast,chen2023accelerating}.
We study greedy decoding with full verification.
Medusa uses multiple parallel prediction heads \citep{cai2024medusa}. Hydra conditions successive heads on previous candidate tokens \citep{ankner2024hydra}.
EAGLE-2 grows dynamic draft trees from confidence estimates \citep{li2024eagle2}.
Block verification changes the target-side acceptance rule for a block of drafts \citep{sun2025block}, which is separate from the draft mask studied here.

\paragraph{Block-parallel drafters.}
DFlash uses target features to predict a block of tokens in parallel \citep{chen2026dflash}.
DFlare learns layer-wise target-feature mixtures to enlarge draft capacity \citep{zhang2026dflare}.
DSpark links successive predictions with a Markov head and uses confidence to decide how many tokens to verify \citep{cheng2026dspark}.
For a DFlash model trained at block size eight, \citet[][Table~8]{chen2026dflash} report that increasing the inference block size from eight to sixteen reduced acceptance length on all three benchmarks.
DStretch keeps the original weights and changes the proposal mask as the block grows.
Appendix~\ref{app:depth} examines how many layers need to protect the native block.

\section{Conclusion}
\label{sec:conclusion}

Block diffusion drafters can draft longer blocks than they train on.
DStretch extends drafts without retraining by hiding new positions from queries in both the native block and the existing extension prefix.
On SPEED-Bench, extending DSpark and DFlash drafts from seven to fourteen tokens with DStretch raises mean acceptance length by 9.59--15.95\% over naive bidirectional extension at the same width.

For Qwen3-4B, training DSpark on five tokens rather than seven reduces estimated matrix FLOPs per step by about 20\%.
With two added positions, the five-token drafter reaches 99.23\% of the seven-token drafter's mean acceptance length.

\section*{Limitations}

Our replays use greedy decoding and full verification.
Sampling or partial verification can change which tokens the target accepts.
Our main comparisons cover two sizes of Qwen3 and two drafters with seven native proposals. Gains may differ with longer native blocks or other readouts.

The preservation argument assumes exact arithmetic and a common starting point.
In BF16, changing the block width can affect rounding and occasionally change the accepted prefix.
Even with exact arithmetic, two widths can reach different points in the same response on later rounds.

We train each architecture once at each width, so the paired intervals capture variation across conversations only.
Our update timings use one fixed batch. Shorter blocks expose fewer labels per step, and the time needed to reach a given acceptance length remains open.

\bibliography{references}

@inproceedings{li2024eagle,
  title = {{EAGLE}: Speculative Sampling Requires Rethinking Feature Uncertainty},
  author = {Li, Yuhui and Wei, Fangyun and Zhang, Chao and Zhang, Hongyang},
  booktitle = {Proceedings of the 41st International Conference on Machine Learning},
  series = {Proceedings of Machine Learning Research},
  volume = {235},
  pages = {28935--28948},
  publisher = {PMLR},
  year = {2024},
  url = {https://proceedings.mlr.press/v235/li24bt.html}
}

@article{li2025eagle3,
  title = {{EAGLE-3}: Scaling up Inference Acceleration of Large Language Models via Training-Time Test},
  author = {Li, Yuhui and Wei, Fangyun and Zhang, Chao and Zhang, Hongyang},
  journal = {arXiv preprint arXiv:2503.01840},
  year = {2025},
  url = {https://arxiv.org/abs/2503.01840v3}
}

@inproceedings{stern2018blockwise,
  title = {Blockwise Parallel Decoding for Deep Autoregressive Models},
  author = {Stern, Mitchell and Shazeer, Noam and Uszkoreit, Jakob},
  booktitle = {Advances in Neural Information Processing Systems},
  volume = {31},
  year = {2018},
  url = {https://arxiv.org/abs/1811.03115}
}

@article{chen2023position,
  title = {Extending Context Window of Large Language Models via Positional Interpolation},
  author = {Chen, Shouyuan and Wong, Sherman and Chen, Liangjian and Tian, Yuandong},
  journal = {arXiv preprint arXiv:2306.15595},
  year = {2023},
  url = {https://arxiv.org/abs/2306.15595v2}
}

@inproceedings{nie2025llada,
  title = {Large Language Diffusion Models},
  author = {Nie, Shen and Zhu, Fengqi and You, Zebin and Zhang, Xiaolu and Ou, Jingyang and Hu, Jun and Zhou, Jun and Lin, Yankai and Wen, Ji-Rong and Li, Chongxuan},
  booktitle = {Advances in Neural Information Processing Systems},
  volume = {38},
  year = {2025},
  url = {https://proceedings.neurips.cc/paper_files/paper/2025/hash/48b383b24230e0e6e649d9c98dae4d8c-Abstract-Conference.html}
}

@inproceedings{leviathan2023fast,
  title = {Fast Inference from Transformers via Speculative Decoding},
  author = {Leviathan, Yaniv and Kalman, Matan and Matias, Yossi},
  booktitle = {Proceedings of the 40th International Conference on Machine Learning},
  series = {Proceedings of Machine Learning Research},
  volume = {202},
  publisher = {PMLR},
  year = {2023},
  url = {https://proceedings.mlr.press/v202/leviathan23a.html}
}

@article{chen2023accelerating,
  title = {Accelerating Large Language Model Decoding with Speculative Sampling},
  author = {Chen, Charlie and Borgeaud, Sebastian and Irving, Geoffrey and Lespiau, Jean-Baptiste and Sifre, Laurent and Jumper, John},
  journal = {arXiv preprint arXiv:2302.01318},
  year = {2023},
  url = {https://arxiv.org/abs/2302.01318}
}

@inproceedings{press2022train,
  title = {Train Short, Test Long: Attention with Linear Biases Enables Input Length Extrapolation},
  author = {Press, Ofir and Smith, Noah A. and Lewis, Mike},
  booktitle = {International Conference on Learning Representations},
  year = {2022},
  url = {https://arxiv.org/abs/2108.12409}
}

@article{wu2026ceiling,
  title = {Ceiling-Clipped Acceptance Histograms Indicate Stranded Speed-up in Block-Diffusion Speculative Decoding},
  author = {Wu, Ephrem},
  journal = {Transactions on Machine Learning Research},
  year = {2026},
  url = {https://arxiv.org/abs/2608.30427v3}
}

@inproceedings{abramovich2026speedbench,
  title = {{SPEED-Bench}: A Unified and Diverse Benchmark for Speculative Decoding},
  author = {Abramovich, Talor and Ashkenazi, Maor and Putterman, Izzy and Chislett, Benjamin and Mitra, Tiyasa and Darvish Rouhani, Bita and Zilberstein, Ran and Geifman, Yonatan},
  booktitle = {Forty-third International Conference on Machine Learning},
  year = {2026},
  url = {https://openreview.net/forum?id=Rl2uQlCoQX}
}

@inproceedings{chen2026dflash,
  title = {{DFlash}: Block Diffusion for Flash Speculative Decoding},
  author = {Chen, Jian and Liang, Yesheng and Liu, Zhijian},
  booktitle = {Proceedings of the 43rd International Conference on Machine Learning},
  series = {Proceedings of Machine Learning Research},
  volume = {306},
  pages = {15343--15355},
  publisher = {PMLR},
  year = {2026},
  url = {https://proceedings.mlr.press/v306/chen26bv.html}
}

@article{cheng2026dspark,
  title = {{DSpark}: Confidence-Scheduled Speculative Decoding with Semi-Autoregressive Generation},
  author = {Cheng, Xin and Yu, Xingkai and Shao, Chenze and Li, Jiashi and Xiong, Yunfan and Qian, Yi and Zhu, Jiaqi and Ma, Shirong and Zhang, Xiaokang and Ye, Jiasheng and Chen, Qinyu and Deng, Chengqi and Yu, Jiping and Dai, Damai and Zhang, Zhengyan and Wei, Yixuan and Tan, Yixuan and Yang, Wenkai and Xu, Runxin and Wu, Yu and Xu, Zhean and Wang, Xuanyu and Chen, Muyang and Tian, Rui and Bi, Xiao and Hao, Zhewen and Chen, Shaoyuan and Cao, Huanqi and Zhang, Wentao and Xu, Anyi and Zhang, Huishuai and Zhao, Dongyan and Liang, Wenfeng},
  journal = {arXiv preprint arXiv:2607.05147},
  year = {2026},
  url = {https://arxiv.org/abs/2607.05147}
}

@inproceedings{li2024eagle2,
  title = {{EAGLE-2}: Faster Inference of Language Models with Dynamic Draft Trees},
  author = {Li, Yuhui and Wei, Fangyun and Zhang, Chao and Zhang, Hongyang},
  booktitle = {Proceedings of the 2024 Conference on Empirical Methods in Natural Language Processing},
  pages = {7421--7432},
  year = {2024},
  url = {https://aclanthology.org/2024.emnlp-main.422/}
}

@inproceedings{sun2025block,
  title = {Block Verification Accelerates Speculative Decoding},
  author = {Sun, Ziteng and Mendlovic, Uri and Leviathan, Yaniv and Aharoni, Asaf and Beirami, Ahmad and Ro, Jae Hun and Suresh, Ananda Theertha},
  booktitle = {International Conference on Learning Representations},
  year = {2025},
  url = {https://openreview.net/forum?id=frsg32u0rO}
}

@inproceedings{cai2024medusa,
  title = {{Medusa}: Simple {LLM} Inference Acceleration Framework with Multiple Decoding Heads},
  author = {Cai, Tianle and Li, Yuhong and Geng, Zhengyang and Peng, Hongwu and Lee, Jason D. and Chen, Deming and Dao, Tri},
  booktitle = {Proceedings of the 41st International Conference on Machine Learning},
  pages = {5209--5235},
  year = {2024},
  url = {https://proceedings.mlr.press/v235/cai24b.html}
}

@article{ankner2024hydra,
  title = {{Hydra}: Sequentially-Dependent Draft Heads for {Medusa} Decoding},
  author = {Ankner, Zachary and Parthasarathy, Rishab and Nrusimha, Aniruddha and Rinard, Christopher and Ragan-Kelley, Jonathan and Brandon, William},
  journal = {arXiv preprint arXiv:2402.05109},
  year = {2024},
  url = {https://arxiv.org/abs/2402.05109}
}

@inproceedings{zhang2026dflare,
  title = {{DFlare}: Scaling Up Draft Capacity for Block Diffusion Speculative Decoding},
  author = {Zhang, Jiebin and Yu, Zhenghan and Liu, Song and Yu, Eugene J. and Li, Zheng and Zhu, Dawei and Duo, Jiangshan and Xiong, Weimin and Song, Yifan and Yu, Guanghua and Zhu, Jianchen and Li, Sujian},
  booktitle = {Proceedings of the 2026 Conference on Empirical Methods in Natural Language Processing},
  pages = {34333--34346},
  year = {2026},
  url = {https://aclanthology.org/2026.emnlp-main.1503/}
}

@inproceedings{sahoo2024masked,
  title = {Simple and Effective Masked Diffusion Language Models},
  author = {Sahoo, Subham Sekhar and Arriola, Marianne and Schiff, Yair and Gokaslan, Aaron and Marroquin, Edgar and Chiu, Justin T. and Rush, Alexander and Kuleshov, Volodymyr},
  booktitle = {Advances in Neural Information Processing Systems},
  year = {2024},
  url = {https://proceedings.neurips.cc/paper_files/paper/2024/hash/eb0b13cc515724ab8015bc978fdde0ad-Abstract.html}
}

@inproceedings{peng2024yarn,
  title = {{YaRN}: Efficient Context Window Extension of Large Language Models},
  author = {Peng, Bowen and Quesnelle, Jeffrey and Fan, Honglu and Shippole, Enrico},
  booktitle = {International Conference on Learning Representations},
  year = {2024},
  url = {https://openreview.net/forum?id=wHBfxhZu1u}
}

@article{yang2025qwen3,
  title = {{Qwen3} Technical Report},
  author = {Yang, An and Li, Anfeng and Yang, Baosong and Zhang, Beichen and Hui, Binyuan and Zheng, Bo and Yu, Bowen and Gao, Chang and Huang, Chengen and Lv, Chenxu and others},
  journal = {arXiv preprint arXiv:2505.09388},
  year = {2025},
  url = {https://arxiv.org/abs/2505.09388}
}

@article{phan2025hle,
  title = {Humanity's Last Exam},
  author = {Phan, Long and Gatti, Alice and Han, Ziwen and Li, Nathaniel and Hu, Josephina and Zhang, Hugh and Zhang, Chen Bo Calvin and Shaaban, Mohamed and Ling, John and Shi, Sean and others},
  journal = {arXiv preprint arXiv:2501.14249},
  year = {2025},
  url = {https://arxiv.org/abs/2501.14249}
}

@inproceedings{koehn2004statistical,
  title = {Statistical Significance Tests for Machine Translation Evaluation},
  author = {Koehn, Philipp},
  booktitle = {Proceedings of the 2004 Conference on Empirical Methods in Natural Language Processing},
  pages = {388--395},
  year = {2004},
  url = {https://aclanthology.org/W04-3250/}
}

@article{su2021roformer,
  title = {{RoFormer}: Enhanced Transformer with Rotary Position Embedding},
  author = {Su, Jianlin and Lu, Yu and Pan, Shengfeng and Murtadha, Ahmed and Wen, Bo and Liu, Yunfeng},
  journal = {arXiv preprint arXiv:2104.09864},
  year = {2021},
  url = {https://arxiv.org/abs/2104.09864}
}

\appendix
\section{Data and Reproducibility}
\label{sec:reproducibility}

\subsection{Datasets}
\label{app:datasets}

We use the Qualitative split of SPEED-Bench v1.1 \citep{abramovich2026speedbench} for our main experiments. It comprises 880 conversations and 1,138 user turns across eleven domains, with 80 conversations per domain.

\subsection{Training Settings}
\label{app:training}

We start from DeepSpec's default training configuration for each architecture \citep{cheng2026dspark}.
We vary the training width across b4, b5 and b7 and keep the filtering threshold fixed at fourteen supervised tokens.
Of the PerfectBlend responses regenerated by Qwen3-4B, 1,339,816 meet this threshold.
We cap each example at 4,096 tokens and sample up to 512 valid anchors per example.

We train each architecture once per width for 26,160 updates with five layers, BF16, seed 42 and a learning rate of 0.0006.
DFlash uses cross-entropy.
DSpark uses a rank-256 Markov head and weights the cross-entropy, L1 and confidence losses by 0.1, 0.9 and 1, respectively.

Each GPU processes one example per microbatch.
We adjust gradient accumulation to keep the global batch size at 512.
DSpark uses eight GPUs and 64 accumulation steps at every width.
For b4, b5 and b7, DFlash uses four, eight and sixteen GPUs with 128, 64 and 32 accumulation steps, respectively.

\subsection{Evaluation Settings}
\label{app:evaluation}

We generate greedy BF16 responses with thinking disabled and stop each turn at EOS or 512 tokens.
We replay the responses with full verification.
Each width in Figure~\ref{fig:prefix-tradeoff}(a) advances by its own matching prefix plus one target token.
For Equation~\eqref{eq:acceptance-length}, we average $1+A_E$ over rounds within each domain and weight domains equally.
The extra target token counts even when the final round clips it.

For Table~\ref{tab:main-results} and the acceptance comparisons in Appendix~\ref{app:width-cost}, we use 20,000 paired bootstrap draws of conversations \citep{koehn2004statistical}.
Within each domain, we resample conversations from Humanity's Last Exam \citep{phan2025hle} separately from the other conversations.
Each draw keeps all turns together and uses the same conversations for every width.

\section{Additional Analysis of Block-Size Extrapolation}
\label{app:prefixes}

\begin{table}[t]
  \centering
  \small
  \begin{tabular*}{\linewidth}{@{\extracolsep{\fill}}l@{}r@{}r@{}r@{}r@{}r@{}r@{}}
    \toprule
    \multirow{2}{*}{Domain} & \multicolumn{3}{c@{}}{DSpark} & \multicolumn{3}{c@{}}{DFlash} \\
    \cmidrule(l){2-4}\cmidrule(l){5-7}
    & Full & Joint & Cond. & Full & Joint & Cond. \\
    \midrule
    Coding & 40.9 & 32.1 & 78.6 & 29.3 & 20.7 & 70.7 \\
    Math & 30.4 & 23.6 & 77.5 & 21.7 & 15.5 & 71.5 \\
    Reasoning & 25.4 & 18.9 & 74.5 & 17.5 & 12.2 & 69.8 \\
    RAG & 18.0 & 12.3 & 68.2 & 11.9 & 6.9 & 58.2 \\
    STEM & 16.0 & 10.5 & 65.6 & 9.7 & 5.8 & 59.6 \\
    Humanities & 14.1 & 9.6 & 68.2 & 9.3 & 6.1 & 65.2 \\
    Multilingual & 10.8 & 8.1 & 74.8 & 8.5 & 6.3 & 73.8 \\
    Writing & 9.3 & 5.4 & 58.2 & 5.0 & 2.4 & 47.4 \\
    QA & 9.0 & 5.2 & 57.9 & 5.2 & 2.5 & 48.4 \\
    Summarization & 8.3 & 4.2 & 50.3 & 4.7 & 2.2 & 46.4 \\
    Roleplay & 4.7 & 3.2 & 68.3 & 2.9 & 2.1 & 73.7 \\
    \midrule
    Pooled & 17.0 & 12.2 & 71.7 & 11.5 & 7.6 & 66.5 \\
    \bottomrule
  \end{tabular*}
  \caption{Full acceptance by domain with Qwen3-4B (\%). Full and Joint are the solid bars and hatched regions in Figure~\ref{fig:native-acceptance}. Cond. divides Joint by Full before rounding. The last row pools counts across domains.}
  \label{tab:domain-acceptance}
\end{table}

\paragraph{Extrapolation beyond the native block.}
Figure~\ref{fig:native-acceptance} and Table~\ref{tab:domain-acceptance} restrict $\mathcal R$ to native rounds with at least 15 reference tokens left, enough for fourteen proposals and a bonus token.
\emph{Full} (solid bars) is the fraction of these rounds in which all seven native proposals match, $p_0(7;\mathcal R)$ in Equation~\eqref{eq:prefix-acceptance}.
\emph{Joint} (hatching) uses the same denominator and requires $A_0=7$ before extension and $A_1=8$ after we append one mask and recompute all eight predictions under full bidirectional attention.
\emph{Conditional} divides Joint by Full to measure how often a full native match extends to eight tokens.
Recomputation can change the first seven predictions, so Joint requires both matches.
The pooled row combines counts across domains. The introduction reports full acceptance over all native rounds.

\paragraph{The cost of naive extension.}
Figure~\ref{fig:prefix-tradeoff}(b) uses the same eligibility rule for DSpark with Qwen3-4B but includes all 96,007 eligible starts, even when the native draft falls short of seven matches.
Holding these starts fixed isolates the effect of widening before the decoding trajectories diverge.
With seven added positions and full bidirectional attention, the \emph{native loss} sums the net decreases in prefix acceptance relative to native drafting over positions one through seven, or 27.03 tokens per 100 starts.
The \emph{extension gain} sums prefix acceptance over positions eight through fourteen. It offsets 16.31 tokens per 100 starts, or 60.34\% of the native loss.
For whole responses, Equation~\eqref{eq:acceptance-length} evaluates each width on its own trajectory.

\section{Proofs and Effective Token Delivery}
\label{app:proofs}

\paragraph{Extending an existing draft.}
For DStretch, let $E' > E$ and fix the inputs and position encodings of the first $Q+E$ slots.
The first $Q+E$ rows of $M_{E'}$ consist of $M_E$ followed by zero columns.
In Equation~\eqref{eq:dstretch-mask}, these zeros lie in the upper-right block for native queries and above the extension diagonal for the first $E$ added queries.
Under the assumptions of Section~\ref{sec:preservation}, induction over layers preserves the states and hence the predictions at these slots.
At a shared start, $A_E=\min(A_{E'},H+E)$.

The proof assumes exact arithmetic.
We check the case $E=0$, $E'=7$ in BF16 at every possible start after the first token on the full split, including positions skipped during decoding.
Across the four drafter--target pairs, $\min(A_7,7)$ differs from $A_0$ at 0.20\% to 0.28\% of starts.

\paragraph{Clipping the final round.}
If $R\geq1$ tokens remain at a shared start on the same greedy response, the round delivers $g_E=\min(1+A_E,R)$ tokens.
For an integer $A\geq0$,
\begin{equation*}
  \min(1+A,R)=1+\sum_{k=1}^{R-1}\mathbf{1}\{A\geq k\}.
\end{equation*}
Under exact arithmetic, native preservation in $g_E-g_0$ cancels all terms through $H$.
Since $A_0\leq H$ and $A_E\leq H+E$,
\begin{equation}
  \label{eq:effective-delivery}
  g_E-g_0 =
  \sum_{j=1}^{E}
  \mathbf{1}\{A_E\geq H+j,\ R>H+j\}.
\end{equation}
Extending the matching prefix through $H+j$ adds a token only if the response continues past that position.
At the last position, the match replaces the correction or bonus token that Equation~\eqref{eq:acceptance-length} counts in every round.

\section{More Results on Protection Depth}
\label{app:depth}

In the full mask sweep (Table~\ref{tab:mask-ablation}, Figure~\ref{fig:mask-widths}), Bidirectional Block and Bidirectional Extension differ only in whether native queries can read added keys.

\begin{table*}[t]
  \centering
  \small
  \begin{tabular*}{\textwidth}{@{\extracolsep{\fill}}l@{}l@{}*{7}{r@{}}r}
    \toprule
    \multirow{2}{*}{Drafter / target} & \multirow{2}{*}{Mask} & \multicolumn{8}{c}{Extension size $E$} \\
    \cmidrule(l){3-10}
    & & 0 & 1 & 2 & 3 & 4 & 5 & 6 & 7 \\
    \midrule
    \multirow{4}{*}{\shortstack[l]{DSpark\\Qwen3-4B}} & Bidirectional Block & \best{3.783} & 3.851 & 3.818 & 3.767 & 3.725 & 3.684 & 3.658 & 3.637 \\
     & Bidirectional Extension & \best{3.783} & \best{3.880} & 3.941 & 3.980 & 3.998 & 4.004 & 3.996 & 3.981 \\
     & DStretch & \best{3.783} & \best{3.880} & \best{3.943} & \best{3.986} & \best{4.011} & \best{4.026} & \best{4.033} & \best{4.037} \\
     & Causal Block & 3.297 & 3.367 & 3.415 & 3.444 & 3.464 & 3.474 & 3.479 & 3.482 \\
    \midrule
    \multirow{4}{*}{\shortstack[l]{DSpark\\Qwen3-8B}} & Bidirectional Block & \best{3.807} & 3.882 & 3.881 & 3.836 & 3.775 & 3.709 & 3.662 & 3.620 \\
     & Bidirectional Extension & \best{3.807} & \best{3.908} & 3.974 & 4.019 & 4.042 & 4.055 & 4.059 & 4.055 \\
     & DStretch & \best{3.807} & \best{3.908} & \best{3.975} & \best{4.024} & \best{4.054} & \best{4.073} & \best{4.082} & \best{4.087} \\
     & Causal Block & 3.365 & 3.444 & 3.497 & 3.532 & 3.555 & 3.568 & 3.576 & 3.579 \\
    \midrule
    \multirow{4}{*}{\shortstack[l]{DFlash\\Qwen3-4B}} & Bidirectional Block & \best{3.427} & 3.477 & 3.433 & 3.363 & 3.315 & 3.277 & 3.249 & 3.226 \\
     & Bidirectional Extension & \best{3.427} & \best{3.482} & 3.509 & 3.521 & 3.522 & 3.521 & 3.519 & 3.512 \\
     & DStretch & \best{3.427} & \best{3.482} & \best{3.510} & \best{3.526} & \best{3.531} & \best{3.534} & \best{3.535} & \best{3.535} \\
     & Causal Block & 2.590 & 2.617 & 2.634 & 2.641 & 2.644 & 2.645 & 2.646 & 2.646 \\
    \midrule
    \multirow{4}{*}{\shortstack[l]{DFlash\\Qwen3-8B}} & Bidirectional Block & \best{3.420} & 3.436 & 3.257 & 3.125 & 3.094 & 3.076 & 3.058 & 3.051 \\
     & Bidirectional Extension & \best{3.420} & \best{3.478} & 3.510 & 3.521 & 3.527 & 3.526 & 3.521 & 3.513 \\
     & DStretch & \best{3.420} & \best{3.478} & \best{3.511} & \best{3.525} & \best{3.534} & \best{3.537} & \best{3.537} & \best{3.537} \\
     & Causal Block & 2.272 & 2.295 & 2.311 & 2.318 & 2.321 & 2.322 & 2.322 & 2.323 \\
    \bottomrule
  \end{tabular*}
  \caption{Absolute acceptance length for all four drafter--target pairs, four masks and extension sizes $E=0,\ldots,7$ on the full 880-conversation split. At $E=0$, the Causal Block layout changes native attention, while the other three layouts coincide. Figure~\ref{fig:mask-widths} plots the same results. Shading marks each column maximum within a model pair, including ties.}
  \label{tab:mask-ablation}
\end{table*}

Does blocking access in the first layer suffice?
We adapt the split B24 control from the DBloom study \citep{wu2026ceiling} without fine-tuning.
We keep all seven added positions mutually visible and vary which layers block access.
With first-layer protection, native queries can read added keys again from the second layer onward.

\begin{table}[!htb]
  \centering
  \small
  \begin{tabular*}{\linewidth}{@{\extracolsep{\fill}}lrrr}
    \toprule
    Drafter / target & None & First & All \\
    \midrule
    \multicolumn{4}{c}{\emph{Native prefix retention (\%)}} \\
    DSpark 4B & 54.69 & 87.51 & \best{99.82} \\
    DSpark 8B & 52.50 & 93.18 & \best{99.87} \\
    DFlash 4B & 51.28 & 85.61 & \best{99.80} \\
    DFlash 8B & 30.36 & 64.92 & \best{99.77} \\
    \midrule
    \multicolumn{4}{c}{\emph{Acceptance length}} \\
    DSpark 4B & 3.637 & 3.924 & \best{3.981} \\
    DSpark 8B & 3.620 & 4.039 & \best{4.055} \\
    DFlash 4B & 3.226 & 3.440 & \best{3.512} \\
    DFlash 8B & 3.051 & 3.357 & \best{3.513} \\
    \bottomrule
  \end{tabular*}
  \caption{Protection depth with a bidirectional extension. The columns indicate which layers hide added keys from native queries. Retention pools starts with seven native matches across domains. Acceptance length weights domains equally. Shading marks the highest value in each row.}
  \label{tab:depth}
\end{table}

Across all 880 conversations, we pool starts on the native trajectory with seven matches and at least 15 reference tokens remaining.
Retention is the fraction that still match all seven after extension (Table~\ref{tab:depth}).
For DFlash with Qwen3-8B, retention rises from 30.36\% without protection to 64.92\% with first-layer protection and 99.77\% with all layers protected.
When each mask follows its own trajectory, protecting every layer also gives the highest acceptance length of the three settings for all four pairs.

\section{Train Short, Draft Long: Cost and Acceptance}
\label{app:width-cost}

\begin{table*}[!t]
  \centering
  \small
  \begin{tabular*}{\textwidth}{@{\extracolsep{\fill}}llrrrrrr@{}}
    \toprule
    \multirow{2}{*}{Drafter} & \multirow{2}{*}{Width} & \multicolumn{4}{c}{Training update} & \multicolumn{2}{c@{}}{Seven proposals} \\
    \cmidrule(lr){3-6}\cmidrule(l){7-8}
    & & Labels & s/step & Time saved (\%) & FLOPs saved (\%) & $\tau$ & $\delta{\tau}$ (\%) \\
    \midrule
    \multirow{3}{*}{DSpark} & b7 & 1,368,776 & 55.515 & 0.00 & 0.00 & 3.781 & $0.00$ \\
     & b5 & 979,840 & 43.649 & 21.37 & 20.33 & 3.752 & $-0.77$ \\
     & b4 & 784,723 & 40.882 & 26.36 & 30.50 & 3.659 & $-3.25$ \\
    \midrule
    \multirow{3}{*}{DFlash} & b7 & 1,368,776 & 44.579 & 0.00 & 0.00 & 3.452 & $0.00$ \\
     & b5 & 979,840 & 35.876 & 19.52 & 20.09 & 3.390 & $-1.81$ \\
     & b4 & 784,723 & 33.482 & 24.89 & 30.13 & 3.272 & $-5.23$ \\
    \bottomrule
  \end{tabular*}
  \caption{Training cost and seven-proposal acceptance length for Qwen3-4B. We time one fixed-batch update at step 3,000 and estimate major matrix work per update. Positive savings denote reductions relative to each drafter's b7. At step 26,160, $\delta{\tau}$ is the signed percentage change $100(\tau_{\mathrm{variant}}/\tau_{\mathrm{b7}}-1)$ on the full split.}
  \label{tab:training-cost}
\end{table*}

\subsection{Acceptance Length at Seven Proposals}

We compare b4+3, b5+2 and native b7 at seven proposals per round (Table~\ref{tab:training-cost}).
We train once per width and architecture for 26,160 updates and evaluate all six drafters on 880 SPEED-Bench conversations with Qwen3-4B.
Training at b5 rather than b4 narrows the acceptance length gap to each architecture's own b7.
The relative change goes from $-3.25\%$ to $-0.77\%$ for DSpark and from $-5.23\%$ to $-1.81\%$ for DFlash.
Paired 95\% confidence intervals over conversations for b5+2 are $[-1.08\%,-0.46\%]$ and $[-2.11\%,-1.52\%]$, respectively.

\subsection{Training Cost}

\paragraph{Theoretical estimates.}
Shorter blocks reduce the number of draft positions per anchor but leave target feature extraction unchanged.
Including this fixed cost, we estimate that the major matrix operations per DeepSpec update require about 20\% fewer FLOPs at b5 and 30\% fewer at b4 than at b7.

\paragraph{Empirical measurements.}
We benchmark the DeepSpec checkpoints at step 3,000 on a fixed batch of 512 examples.
For Table~\ref{tab:training-cost}, we fix the anchors and time one DeepSpec update per width on a single H200 in each of two opposite width orders after warmup, synchronizing before and after each update.
Relative to b7, b5 reduces mean step time by 21.37\% for DSpark and 19.52\% for DFlash.
It also supplies 28.41\% fewer labels, counting repeated targets across anchors, so time per million labels rises by 9.84\% and 12.42\%, respectively.

\section{Why Does Delayed Stretch Work?}
\label{app:ablations}
\label{app:interventions}
\label{app:fixed-prefix-controls}

\begin{figure*}[!t]
  \centering
  \includegraphics[width=\textwidth]{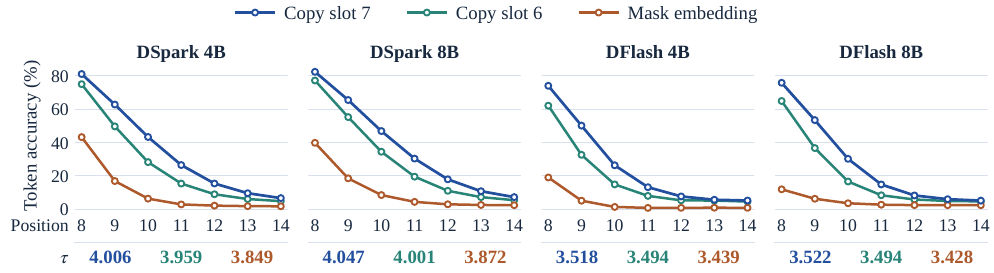}
  \caption{Token accuracy at positions 8--14 with seven added slots and a two-layer delay. Each panel compares a mask embedding and unscaled copies of slots six and seven at the same starts. Values below each panel follow the legend order and give acceptance length $\tau$ measured along each initialization's own decoding trajectory.}
  \label{fig:extension-positions}
\end{figure*}

In the two-layer delay studied here, each added slot starts from the same residual state of native slot seven.
How can identical copies yield distinct, accurate predictions?

\paragraph{Extension block initialization.}
For $7+7$, Figure~\ref{fig:extension-positions} compares three initializations at common starts where at least 14 reference tokens remain and native drafting and all three variants match the first seven.
We score each position separately, even after an earlier mismatch.
Copying slot seven outperforms copying slot six and inserting a mask embedding at every added position across all four model pairs.
Its advantage over slot six peaks at position 10 for DSpark and 9 for DFlash.
It also gives the highest acceptance length in independent full-response replays.

\begin{figure*}[!t]
  \centering
  \includegraphics[width=\textwidth]{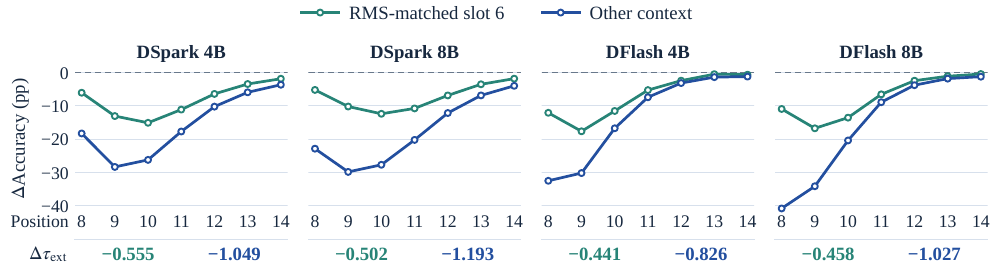}
  \caption{RMS-matched replacements. The donor swap and its baseline use the same matched starts.}
  \label{fig:delay-controls}
\end{figure*}

\begin{figure}[!htb]
  \centering
  \includegraphics[width=\linewidth]{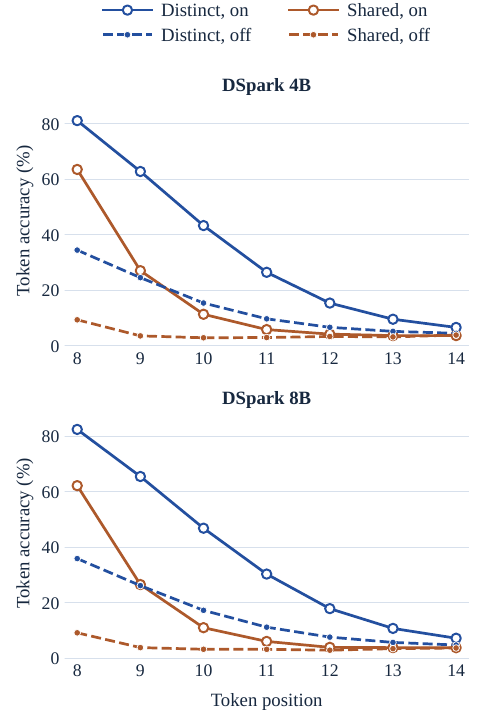}
  \caption{DSpark accuracy (\%) by RoPE phase with Markov correction on (solid) and off (dashed).}
  \label{fig:markov-readout}
\end{figure}

Figures~\ref{fig:delay-controls}--\ref{fig:markov-readout} fix the seven native predictions. For each model, $\mathcal S$ includes all starts with seven matches and at least 14 reference tokens, even those skipped during decoding.
Delayed Stretch ($D$) copies slot seven after two layers with distinct RoPE phases.
Only the donor swap restricts $\mathcal S$ to matched starts for both the variant and its baseline.
Accuracy $\mathrm{Acc}^{(v)}_j$ is the percentage of starts where variant $v$ matches at position $j$, even after earlier extension errors.
Its change in percentage points is
\begin{equation*}
  \Delta\mathrm{Acc}^{(v)}_j =
  \mathrm{Acc}^{(v)}_j - \mathrm{Acc}^{(D)}_j.
\end{equation*}
For predictions $\hat y_{s,k}^{(v)}$ and references $y_{s,k}$, conditional accepted extension length counts consecutive matches from position~8,
\begin{equation*}
  \tau_{\mathrm{ext}}^{(v)} =
  \frac{1}{|\mathcal S|}\sum_{s\in\mathcal S}
  \sum_{j=8}^{14}\prod_{k=8}^{j}
  \mathbf{1}\{\hat y_{s,k}^{(v)}=y_{s,k}\}.
\end{equation*}
Unlike the trajectory averages in Figure~\ref{fig:extension-positions}, this measure pools starts across domains and excludes correction and bonus tokens.
Figures~\ref{fig:delay-controls}--\ref{fig:native-access} mark zero with gray dashes and give $\Delta\tau_{\mathrm{ext}}^{(v)}=\tau_{\mathrm{ext}}^{(v)}-\tau_{\mathrm{ext}}^{(D)}$ in tokens below each panel.
Positive changes favor $v$ and negative changes favor $D$.

\begin{figure*}[!t]
  \centering
  \input{figure/phase-sharing}\par
  \medskip
  \input{figure/native-access}
\end{figure*}

\paragraph{Context-dependent representations.}
Figure~\ref{fig:delay-controls} initializes added slots from slot six or another conversation's slot seven, matching the root mean square (RMS) of the original state.
We match the anchor token and choose the nearest absolute position.
Both substitutions reduce accuracy throughout.
The donor swap cuts DSpark 4B's $\tau_{\mathrm{ext}}$ from 2.200 to 1.151 tokens, suggesting context-specific information beyond state magnitude.

\paragraph{Position differentiation.}
Distinct RoPE phases \citep{su2021roformer} let identical copies weight the same keys differently.
Sharing slot seven's phase (Figure~\ref{fig:phase-sharing}) reduces $\tau_{\mathrm{ext}}$ from 1.414 to 0.018 tokens on DFlash 4B.
At position~8, accuracy falls by 17.58--20.24 points for DSpark with Markov correction and 72.73--74.55 for DFlash.
On the wider set of all starts with seven correct native proposals and an eighth reference token, DFlash 4B's rate of repeating the seventh token rises from 7.99\% to 98.97\%, against 1.08\% in the reference.

\paragraph{Native information access.}
Copying slot seven does not replace continued access to native states.
In Figure~\ref{fig:native-access}, we block added queries from attending to native keys in the remaining three layers while retaining access to target history and preceding added slots.
Accuracy falls at every position, and $\tau_{\mathrm{ext}}$ drops from 1.414 to 0.105 tokens on DFlash 4B.
Losses are largest early in the extension.
Smaller losses farther out may partly reflect lower baseline accuracy.

\paragraph{Discussion: The role of Markov correction.}
Figure~\ref{fig:markov-readout} toggles DSpark's Markov correction on fixed backbone outputs within each phase setting of Figure~\ref{fig:phase-sharing}.
Only at position~8 do corrected paths share a fixed predecessor, token seven.
Even without correction, DSpark's phase gaps of 25.09 and 26.72 points on 4B and 8B are smaller than DFlash's.
Correction narrows these gaps by 7.51 and 6.48 points (95\% intervals $[6.71,8.32]$ and $[5.66,7.28]$).
We use 20,000 paired, unstratified bootstrap resamples of all 880 conversations, including those without eligible starts.
At positions~9--14, each corrected path uses its own previous prediction.
Correction benefits distinct phases more, widening the gap.
Both settings gain through position~13.
At position~14, shared-phase accuracy changes by $-0.19$ points on 4B and $+0.11$ on 8B.

\end{document}